\documentclass[10pt,twocolumn,letterpaper]{article}

\usepackage[pagenumbers]{cvpr} % To force page numbers, e.g. for an arXiv version

\usepackage{algorithm}
\usepackage{algpseudocode}
\usepackage{booktabs}
\usepackage{multirow}
\usepackage{float}
\usepackage[table]{xcolor}
\definecolor{oursblue}{RGB}{232,244,252}
\definecolor{cvprblue}{rgb}{0.21,0.49,0.74}
\usepackage[pagebackref,breaklinks,colorlinks,allcolors=cvprblue]{hyperref}

\def\confName{CVPR}
\def\confYear{2027}

\title{StreamJIT: Duplex inference for Timely Proactive Video Interaction}

\author{%
  Xuyi Yang\textsuperscript{1,*} \quad
  Xiaohan Wang\textsuperscript{2,*} \quad
  Wenhao Zhang\textsuperscript{3} \quad
  Chenlong Wang\textsuperscript{4} \quad
  Ziyu Xu\textsuperscript{5}\\
  Hohin Kwan\textsuperscript{1} \quad
  Zheng Ji\textsuperscript{2} \quad
  Songlin Yang\textsuperscript{1} \quad
  Anyi Rao\textsuperscript{1,\ensuremath{\dagger}}\\[4pt]
  {\small
    \textsuperscript{1}HKUST MMLab \quad
    \textsuperscript{2}Wuhan University \quad
    \textsuperscript{3}Peking University}\\
  {\small
    \textsuperscript{4}Johns Hopkins University \quad
    \textsuperscript{5}Carnegie Mellon University}\\[2pt]
  {\footnotesize
    \textsuperscript{*}Equal contribution. \qquad
    \textsuperscript{\ensuremath{\dagger}}Corresponding author.}\\[3pt]
  {\small \textbf{Project page:} \url{https://yxy0807.github.io/StreamJIT/}}
}

\begin{document}

\twocolumn[{%
    \renewcommand\twocolumn[1][]{#1}
    \maketitle
    \vspace{-2em}

    \begin{minipage}{\textwidth}
        \centering
        \includegraphics[width=\linewidth]{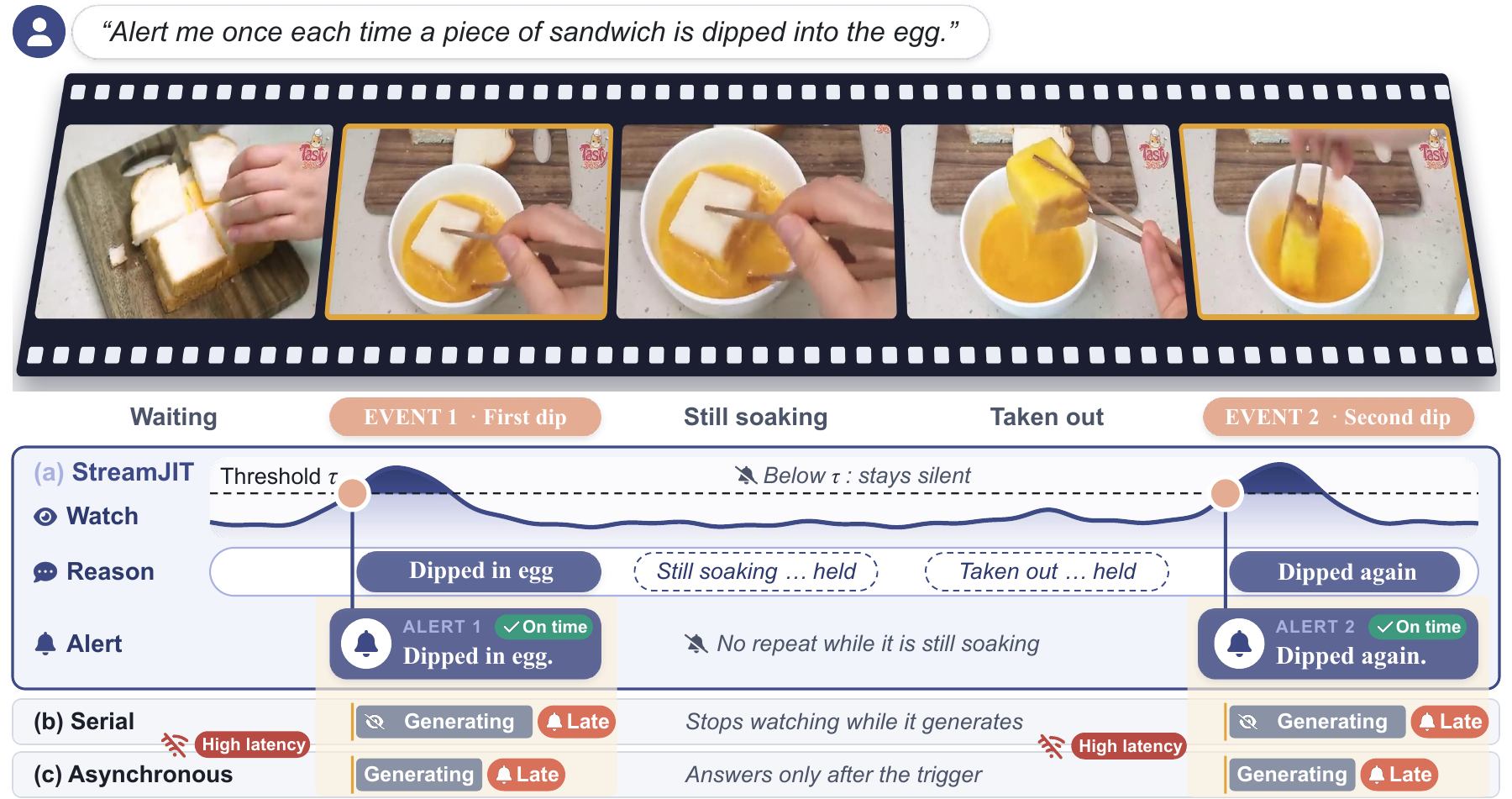}
        % \vspace{-1em}
        \captionof{figure}{\textbf{StreamJIT: low-latency responses with precise proactive notifications.} \textbf{Task:} Alert once per dip into egg, without repeating while soaking. \textbf{(a)} StreamJIT observes and prepares answers in parallel, delivering one alert per event. Dashed/solid blue boxes denote held/delivered candidates. \textbf{(b)} Serial generation pauses observation and incurs high latency. \textbf{(c)} Asynchronous execution maintains observation but delays answer preparation until after triggering.}
        \label{fig:teaser}
    \end{minipage}
    \vspace{2em}
}]

% \maketitle
\begin{abstract}
Proactive streaming video interaction requires systems to continuously execute monitoring requests and respond promptly when target events occur.
Existing methods leave answer generation on the post-trigger critical path, while event coverage alone does not establish whether notification timing and frequency satisfy the monitoring request.
To address these limitations, we propose \textbf{StreamJIT (Just-in-Time)}, which decouples answer preparation from notification delivery to enable low-latency responses and accurate proactive notifications.
Its duplex architecture advances perception and candidate answer generation in parallel on shared visual features, moving part of answer computation before triggering while maintaining continuous observation.
A temporal notification module learns when to deliver these candidates through request-level sequence supervision, treating valid notification times for each event as alternatives while jointly constraining event coverage, response timing, and notification counts.
We further introduce \textbf{JIT-Respond} and request fulfillment rate (RFR) to evaluate complete request fulfillment across single-occurrence, recurring-event, and no-event monitoring scenarios.
On JIT-Respond, StreamJIT achieves an RFR of 38.96\%, compared with 15.58\% for its Qwen3-VL-4B-Instruct backbone baseline.
This work highlights the effectiveness of duplex architecture for streaming video models, paving the way for future bounded-memory streaming systems.
\end{abstract}
\section{Introduction}
\label{sec:intro}

In proactive video interaction, a user always delegates an ongoing monitoring task to an assistant through a single request~\cite{chen2024videollm,wang2025proactivevideoqa,du2026liveprobench}. As shown in \cref{fig:teaser}, a user may ask, ``Alert me once each time a piece of sandwich is dipped into the egg.'' Fulfilling this request requires each notification to reach the user promptly once an addition becomes visually evident. It also requires reporting each new addition exactly and remaining silent when no addition occurs~\cite{chatterjee2026don,zhao2026pasbench,song2026interactionbench}. This raises a central question: How can a streaming video assistant deliver low-latency responses while maintaining accurate notification behavior throughout an ongoing monitoring task?

Achieving this goal poses two challenges. First, low-latency interaction requires prompt response delivery while maintaining continuous observation~\cite{fu2026streamflow,yan2026proact,yang2026livestarpro,zhang2026hermes}. As shown in \cref{fig:teaser}, serial execution can interrupt observation during answer generation~\cite{chen2024videollm,wang2025videollm,wang2026moss,zhang2026aero}, potentially missing subsequent events. Asynchronous methods such as Dispider~\cite{qian2025dispider,ding2025streammind,yang2025streamagent,yang2026mage}preserve continuous observation, but defer answer generation until after triggering, leaving substantial computation on the critical path to response delivery. Second, notification accuracy requires covering all target events specified by the monitoring request without issuing redundant or unsupported alerts. Existing coverage-based evaluations emphasize whether target events are detected but fail to account for false-positive notifications, where an alert is issued without a corresponding target event~\cite{wang2025videollm,azad2026streamready,wang2026mmduet2,kim2026stride}. Frequent notification can therefore provide a shortcut to higher event coverage, even when the resulting notification sequence fails to fulfill the monitoring request~\cite{chatterjee2026don,zhao2026pasbench}.

To address these challenges, we propose \textbf{StreamJIT}, a unified system for low-latency and accurate proactive notifications in streaming video. Its duplex architecture~\cite{defossez2024moshi,zhang2024beyond} separates continuous answer preparation from selective delivery, enabling candidate responses to be prepared alongside ongoing perception. A temporal notification module governs delivery through temporal evidence modeling and request-level sequence supervision, accounting for both missed and excess notifications.

Within this architecture, the perception and reasoning streams share visual encoding but advance independently as observations arrive. Specifically, the perception stream extracts request-conditioned representations and predicts notification probabilities from evolving visual evidence. In parallel, the reasoning stream maintains a bounded visual KV cache~\cite{xiao2024efficient,xu2026streamingvlm} and generates candidate answers as new visual features arrive, independently of notification triggers. By overlapping answer preparation with perception and notification processing, this execution scheme moves part of answer computation before triggering, reducing post-trigger preparation time while maintaining continuous observation.

To determine when these candidates should be delivered, the notification module integrates current and historical visual evidence to track event progression. Instead of supervising notification decisions independently at each observation, we optimize a request-level sequence objective that treats valid notification times within each event window as alternatives~\cite{graves2006connectionist} while penalizing both missed and excess alerts. These requirements also motivate \textbf{JIT-Respond}, a benchmark covering single occurrence, recurring event, and no event monitoring scenarios. Its request fulfillment rate (RFR) considers a request successful only when all required events receive timely notifications without extra alerts.

Experiments show that StreamJIT achieves an RFR of 38.96\% on JIT-Respond, outperforming the strongest model baseline by 18.18 percentage points, with leading performance on multiple external proactive-response benchmarks~\cite{niu2025ovo,zhao2026pasbench,chatterjee2026don}. In real-time evaluation on a fixed subset, it achieves a mean answer delivery latency of 0.509\,s and the highest real-time RFR of 42.67\%, combining fast responses with accurate notifications.

Our contributions are threefold:
\begin{itemize}
    \item \textbf{A low-latency duplex response architecture.} Shared visual encoding supports concurrent perception and answer preparation, reducing redundant visual computation and enabling fast, low-latency responses.
    \item \textbf{A temporal proactive notification module.} Temporal evidence modeling and request-level sequence constraints jointly address event coverage, response timing, and notification counts, enabling autonomous decisions about when to notify or remain silent while reducing missed events, false alarms, and duplicate alerts.
    \item \textbf{JIT-Respond, a benchmark for proactive streaming video interaction.} The benchmark covers complex streaming notification scenarios and uses RFR to jointly assess event coverage, duplicate alerts, and false alarms, measuring complete monitoring-task fulfillment.
\end{itemize}
\section{Related Work}
\label{sec:related_work}

\subsection{Proactive Streaming Video Models}

VideoLLM-online~\cite{chen2024videollm} models responses and silence over continuous video inputs. Subsequent methods use informativeness, query relevance, and evidence readiness to determine response timing~\cite{wang2025videollm,azad2026streamready,zhang2026progressive}, while OneStreamer~\cite{zeng2026onestreamer} combines hierarchical caption memory with selective state supervision. Cross-time decision optimization has also received attention: MMDuet2~\cite{wang2026mmduet2} optimizes proactive interaction through multi-turn reinforcement learning, and STRIDE~\cite{kim2026stride} models activation sequences through temporal denoising. StreamJIT explicitly incorporates complete request fulfillment into its training objective, maximizing the total probability of notification sequences that jointly satisfy event coverage, valid response windows, and notification frequency requirements.

\subsection{Decoupled Perception and Response}

Separating monitoring from answer generation supports continuous video interaction.~\cite{qian2024streaming,di2025streaming}
Dispider~\cite{qian2025dispider} maintains perception while asynchronously generating triggered responses, whereas StreamBridge~\cite{wang2026streambridge} and Em-Garde~\cite{zheng2026garde} control response initiation through lightweight activation and proposal matching, respectively. Another line of work explores concurrent observation and reasoning or generation through incremental thoughts, cache management, and positional encoding~\cite{guan2026video,zhang2026think,lin2026speak,chen2025live}. StreamJIT further decouples candidate answer preparation from user-facing delivery, using shared visual encoding to support parallel notification decisions and answer preparation, reducing the computation remaining after a trigger for low-latency responses.

\subsection{Evaluation of Proactive Video Interaction}

StreamingBench and OVO-Bench evaluate complementary aspects of online understanding and active responding~\cite{lin2026streamingbench,niu2025ovo}. More targeted protocols examine evidence availability, response timing, event coverage, and false alarms~\cite{azad2026streamready,chatterjee2026don,ma2026trace}; SPOT-Bench~\cite{chatterjee2026don}, in particular, uses Timeliness-F1 to evaluate predictions across complete videos. IPIBench and StreamVibe-Bench extend evaluation to changing monitoring requests and explicit, implicit, or evolving user intents~\cite{li2026ipibench,liu2026streamvibe}. 
Recent benchmarks also test silence directly: PaSBench-Video pairs risk videos with no-risk clips~\cite{zhao2026pasbench}, RealStreamEval penalizes verbose responding~\cite{wen2026evostreaming}, and LiveProBench, InteractionBench, and P$^3$IBench separate premature, missed, repeated, and false responses or stress appropriate restraint~\cite{du2026liveprobench,song2026interactionbench,cui2026perception}. Complementing these benchmarks, JIT-Respond emphasizes complete request fulfillment under different notification frequency requirements, with RFR measuring whether all targets receive timely notifications without excess alerts.
\section{Method}
\label{sec:method}

\begin{figure*}[!t]
    \centering
    \includegraphics[width=\textwidth]{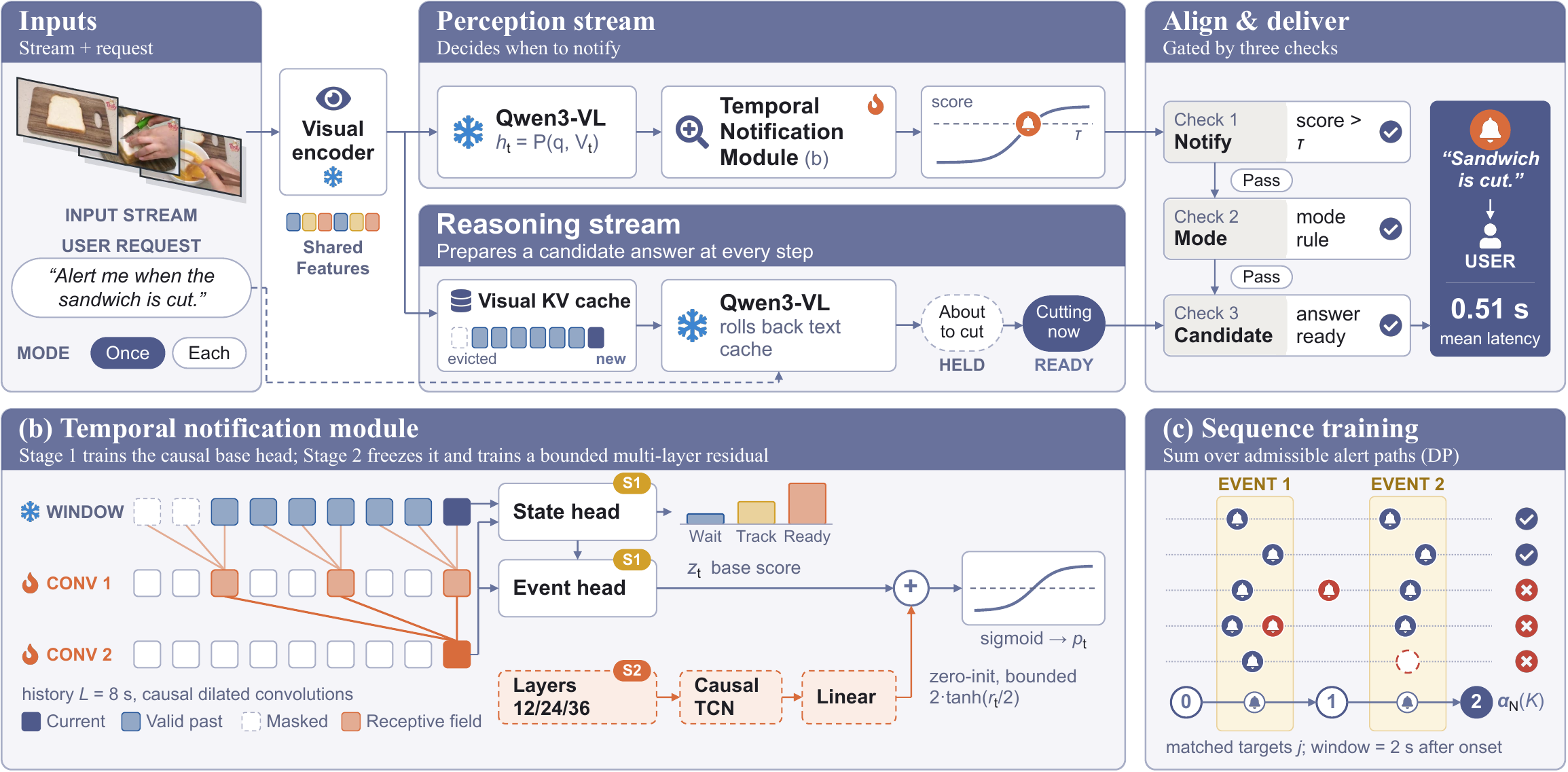}
    \caption{\textbf{Overview of StreamJIT.} (a) Perception and answer reasoning run in parallel on shared visual features, with notification decisions and a delivery controller jointly governing candidate output. (b) The temporal proactive notification module combines a base state-and-event head with a bounded causal residual correction. (c) Training aggregates admissible notification sequence probabilities through dynamic programming. The backbone remains frozen; the two stages train the base notification head and residual branch, respectively.}
    \label{fig:method}
\end{figure*}
\vspace{-2pt}
% In this section, we introduce how StreamJIT combines continuous answer preparation with selective notification for low-latency proactive video interaction. We first describe the duplex architecture and delivery mechanism (\cref{subsec:architecture}), then present temporal notification modeling and its request-level sequence objective (\cref{subsec:temporal_notification}), and finally detail the two-stage training procedure (\cref{subsec:training}).

% Given a monitoring request $q$ and a progressively arriving video stream $X=\{x_t\}$, the system prepares candidate answers from current and past observations and autonomously decides when to notify or remain silent. The request specifies a monitoring target and single-occurrence or recurring notification requirements. As shown in \cref{fig:method}, the duplex architecture advances perception and answer preparation in parallel, the notification module predicts response timing, and the delivery controller enforces the request's output constraints.

\textbf{StreamJIT} takes a monitoring request $q$ and a progressively arriving video stream $X=\{x_t\}$, and decides at each time step whether to notify the user or remain silent.
As shown in \cref{fig:method}, it consists of two components built on a frozen vision-language backbone.
The duplex architecture (\cref{subsec:architecture}) prepares candidate answers in parallel with perception, and the temporal notification module (\cref{subsec:temporal_notification}) determines when these candidates are delivered.

\subsection{Low-Latency Duplex Architecture}
\label{subsec:architecture}

% We describe how candidate answers are prepared alongside continuous perception and how the two streams converge on actual notifications. The key is to initiate answer preparation independently of notification triggers while retaining control over delivery.

The duplex architecture separates answer preparation from answer delivery.
Under such architecture, candidate answers are generated continuously, whereas delivery is controlled by the notification decision.

\paragraph{Parallel streams on shared visual features.}
Notification decisions and answer generation rely on the same visual evidence but serve different purposes. 
On top of this encoder, the perception and reasoning streams advance independently as new observations arrive:
% We share visual encoding while the perception stream processes event evidence and the reasoning stream prepares candidate answers, advancing independently as observations arrive:
\begin{equation}
\begin{aligned}
V_t &= E_\phi(\mathcal W_t),
& h_t &= P_\phi(q,V_t),\\
\widetilde p_t &= H_\theta(h_{\leq t}),
& \widehat a_t &= G_\psi(q,\Delta V_t,\mathcal C_{t^-}).
\end{aligned}
\label{eq:architecture}
\end{equation}
where 
$E_\phi$ encodes the current observation window $\mathcal W_t$, 
$P_\phi$ extracts the request-conditioned representation $h_t$, 
and $H_\theta$ predicts the notification probability $\widetilde p_t$ from current and historical representations. 
The reasoning module $G_\psi$ generates a candidate answer $\widehat a_t$ using newly arriving visual features $\Delta V_t$ and retained visual context $\mathcal C_{t^-}$.
Since $G_\psi$ is invoked on every visual update rather than after a notification is triggered, answer preparation overlaps with perception and notification.
The reasoning stream maintains a bounded visual KV cache to reuse visual context, and rolls back the text cache after each generation so that undelivered candidates do not accumulate in the context.
Cache management and execution scheduling are detailed in the appendix.

% Candidate generation is independent of notification triggers, allowing it to overlap with perception and notification processing and move part of answer computation before triggering. The reasoning stream maintains a bounded visual KV cache to reuse context and rolls back candidate-text cache states after each generation, preventing undelivered text from accumulating and affecting subsequent answers. Cache updates and execution scheduling are detailed in the appendix.

\paragraph{Notification-controlled delivery.}
% The notification head takes the monitoring request and visual history as input, while the delivery controller records previous deliveries. 
Candidates and notification decisions are aligned by observation index.
A candidate is delivered only when the notification probability $\widetilde p_t$ exceeds a fixed threshold, the corresponding candidate is complete, and the controller permits delivery.
Single-occurrence requests suppress further outputs after the first delivery; recurring requests continue monitoring with a fixed minimum inter-notification interval. Sequence-level training shapes notification scores, while the controller enforces the request's delivery constraints.

A candidate that finishes first waits for the notification decision; a notification that finishes first waits for its corresponding candidate. Let $d_t$ and $c_t$ denote their respective wall-clock completion times for the same observation. The earliest time at which both are available is $\max(d_t,c_t)$, and the remaining wait after the notification decision is
\begin{equation}
\ell_t^{\mathrm{remain}}=\max(0,c_t-d_t).
\label{eq:remaining_latency}
\end{equation}
Overlapping candidate preparation with notification processing reduces the answer generation remaining after a notification decision, without turning continuous computation into continuous output.

\subsection{Temporal Proactive Notification Module}
\label{subsec:temporal_notification}

With candidate answers prepared by the duplex architecture, we describe the notification mechanism. The module tracks event progression through a causal temporal network and learns necessary notifications over complete monitoring tasks through request-level sequence supervision.

\paragraph{Causal temporal evidence modeling.}
The same event may remain evident across consecutive observations yet typically requires only one alert. To distinguish event stages with similar local appearances, the base notification head aggregates current and historical request-conditioned representations through two causal temporal convolution layers~\cite{bai2018empirical,van2016wavenet}:
\begin{equation}
\begin{aligned}
u_t &= T_\theta(h_{t-L:t},m_{t-L:t}),\\
s_t &= f_{\mathrm{state}}(h_t)+f_\Delta(u_t),\\
z_t &= f_{\mathrm{event}}([u_t,s_t]).
\end{aligned}
\label{eq:temporal_notification}
\end{equation}
Here, $L$ is the history length, and $m$ identifies valid observations, distinguishing missing positions from observed evidence. The temporal representation $u_t$ refines the current observation's state prediction and is combined with state logits $s_t$ to produce the notification logit $z_t$.

The states are \texttt{WAIT}, \texttt{TRACK}, and \texttt{READY}, representing waiting, event tracking, and evidence readiness. The event head uses continuous state logits rather than treating \texttt{READY} as a hard notification gate. State supervision helps distinguish event stages, while sequence supervision constrains the corresponding notification behavior, allowing persistent evidence readiness without repeated alerts.

To refine notification decisions using representations at different depths, we fuse normalized features from multiple backbone layers and produce a correction $r_t$ through a causal temporal residual branch:
\begin{equation}
\widetilde p_t
=
\sigma\!\left(z_t+2\tanh(r_t/2)\right).
\label{eq:residual_correction}
\end{equation}
The bounded correction limits adjustments to the base score, while zero initialization of the residual output layer starts training from the base notification behavior.~\cite{zhang2023adding} Layer selection, feature fusion, and network configurations are provided in the experimental setup and appendix.

\paragraph{Request-level sequence constraints.}
An event typically permits notification within a time window. Independently labeling all observations in that window as positive may encourage repeated outputs, whereas selecting a single positive excludes other valid times. We treat valid notification times within a window as alternatives and supervise sequences that fulfill the complete request.

For a task with a complete, reviewed event list, let $\mathcal E=\{e_1,\ldots,e_K\}$ denote the required targets, where $e_j$ is the earliest time at which target $j$ has sufficient visual evidence. Single-occurrence requests retain the first target, while recurring requests retain all targets. A reviewed observation time $t_i$ can match target $j$ when
\begin{equation}
M_{ij}=\mathbf 1[e_j\leq t_i\leq e_j+\delta],
\label{eq:matching_window}
\end{equation}
where the benchmark uses $\delta=2\,\mathrm{s}$. An admissible sequence must cover the required targets in order, issue notifications within their corresponding windows, and contain no unmatched extra alerts. Let $\mathcal A(q,\mathcal E)$ denote the admissible set. The training objective is
\begin{equation}
\mathcal L_{\mathrm{seq}}
=
-\frac{1}{N}
\log
\sum_{\mathbf y\in\mathcal A(q,\mathcal E)}
P_\theta(\mathbf y\mid q,X),
\label{eq:sequence_objective}
\end{equation}
where $N$ is the number of reviewed observations used for supervision and $\mathbf y$ is a sequence of notification and silence decisions. This objective aggregates the probabilities of alternative valid notification choices while constraining event coverage, response timing, and notification counts. Only sequences satisfying the complete request contribute to the success probability, so invalid alerts cannot increase it.

\paragraph{Dynamic programming.}
During training, we exploit the ordering of annotated targets to compute the total admissible sequence probability through dynamic programming, avoiding enumeration. Let $p_i$ be the notification probability at $t_i$ in the current training stage, and let $\alpha_i(j)$ denote the total probability of paths that have matched exactly the first $j$ targets after processing the first $i$ reviewed observations, with all preceding notifications valid. We initialize $\alpha_0(0)=1$ and all others to zero. For recurring requests,
\begin{equation}
\begin{aligned}
\alpha_i(j)
={}&(1-p_i)\alpha_{i-1}(j)\\
&+M_{ij}p_i\alpha_{i-1}(j-1).
\end{aligned}
\label{eq:sequence_recurrence}
\end{equation}
\vspace{-2pt}
The second term is omitted when $j=0$. The first term remains silent; the second issues a notification within a valid window and matches the next target. The terminal value $\alpha_N(K)$ aggregates all successful paths and is used to compute the sequence loss. Duplicate or out-of-window notifications do not enter admissible paths.

For single-occurrence requests, the recurrence enters an absorbing state after the first valid match, corresponding to the execution rule that suppresses outputs after the first delivery. Recurring requests require coverage of all targets, while no-event requests require silence at every reviewed observation. For tasks with incomplete event lists, we use weighted binary cross-entropy on available labels. Unreviewed observations provide temporal context but receive no direct event supervision.

\subsection{Training Procedure}
\label{subsec:training}

Building on the notification network and sequence objective, we use two-stage training: first learning base states and notification decisions, then refining notification scores with multi-layer features. The vision-language backbone remains frozen throughout.

\paragraph{Stage 1: Base notification head.}
We update the temporal network, state head, and event head with the joint objective
\begin{equation}
\mathcal L_{\mathrm{base}}
=
\lambda_{\mathrm{state}}\mathcal L_{\mathrm{state}}
+
\lambda_{\mathrm{event}}\mathcal L_{\mathrm{event}}.
\label{eq:base_training}
\end{equation}
The state loss uses class-weighted cross-entropy, while the event loss uses the request-level sequence loss or weighted binary cross-entropy according to annotation completeness. This stage uses base notification probabilities $p_i=\sigma(z_i)$ and balances loss contributions at the task level.

\paragraph{Stage 2: Residual branch.}
We freeze the base notification head and update only the causal temporal residual branch, computing the event loss with corrected probabilities $p_i=\widetilde p_i$. Loss weights, optimization settings, and long-sequence training details are provided in the appendix.
\section{JIT-Respond Dataset}
\label{sec:data}

\providecommand{\mOnce}{\textsc{Once}}
\providecommand{\mEach}{\textsc{Each}}

\begin{figure*}[!t]
    \centering
    \includegraphics[width=\textwidth]{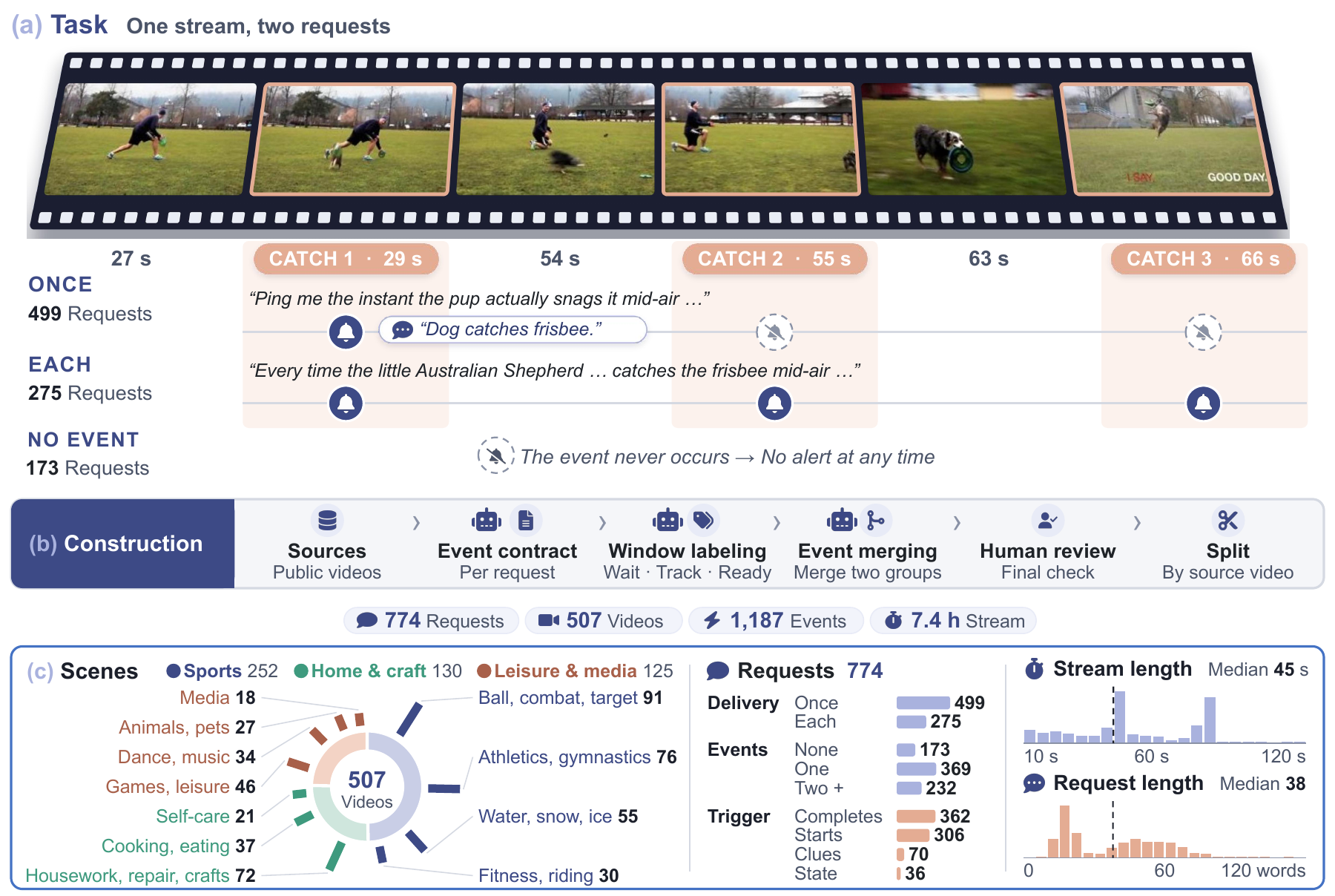}
    \caption{\textbf{Overview of JIT-Respond.} (a) Monitoring requests specify a single notification, one per occurrence, or silence when no target event occurs. (b) Data construction pipeline. (c) Video and request composition.}
    \label{fig:data}
\end{figure*}

In this section, we introduce \textbf{JIT-Respond}, a benchmark for proactive notifications during continuous video monitoring.
% and illustrate the design overview and collection details in the following paragraphs.

% We define the task and target abilities, describe data construction and statistics, and present an evaluation protocol that jointly measures event coverage and excess notifications. The benchmark contains \textbf{507 videos, 774 monitoring requests, and 41,751 observation windows}, of which 13,162 have verified state labels. \Cref{fig:data} illustrates the task, data composition, and construction pipeline.

% \paragraph{Motivation.}
% Existing proactive-response benchmark~\cite{chen2024videollm,azad2026streamready,kim2026stride} score whether target events are detected, yet neglect whether extra alerts are necessary.
% Such evaluation principal can be easily hacked by notification frequency.
% We therefore propose \textbf{JIT-Respond} to close this gap.
% Each request of the benchmark specifies a notification mode, \mOnce{} that expects one notification at the first occurrence, and \mEach{} that expects one per occurrence.
% We pair the same video with requests in both modes, instructing model to follow the request rather than react to whatever looks salient in the video.
% Moreover, we prepare a fifth of the requests have no target event on purpose where the only correct output is ``silence''.
% Together, these requests test whether a model notifies on time, on the right number of times, and stays silent when it should, providing a diagnostic testbed for our work.
\paragraph{Motivation.}
Existing proactive-response benchmarks~\cite{chen2024videollm,azad2026streamready,kim2026stride} score whether target events are detected but not whether extra alerts are issued, so a model can inflate its score simply by alerting more often.
PaSBench~\cite{zhao2026pasbench} evaluates first-warning timing and content correctness, but does not explicitly enforce request-level notification counts or penalize every additional warning.
We introduce \textbf{JIT-Respond} to evaluate complete monitoring-request fulfillment under explicit notification-frequency requirements.
Each request specifies a delivery mode: \textsc{Once} expects a single alert at the first occurrence, and \textsc{Each} one per occurrence.
Pairing the same video with requests in both modes forces a model to follow the request rather than react to visual salience.
About a fifth of the requests intentionally contain no target event, so the only correct response is silence.
Together, these requests test whether a model alerts on time, the right number of times, and stays silent when it should.

\paragraph{Data collection \& construction.}
We build a training split and an evaluation benchmark with the same pipeline, partitioned by source video.
Candidate requests come from the event-alert data of JoyAI-VL-Interaction~\cite{yao2026joyai}, whose videos originate from ActivityNet~\cite{yu2019activitynet,caba2015activitynet} and two subsets of TimeLens-100K~\cite{zhang2026timelens}.
Each request is first given an explicit event specification, whose trigger and reset conditions define what counts as an occurrence and how consecutive occurrences are separated.
Observation windows are then causally labeled as \texttt{WAIT}, \texttt{TRACK}, or \texttt{READY} and aggregated into events, each with its onset at the first moment of sufficient visual evidence.
Labels come from two independent groups of MLLMs and are verified by annotators, who confirm the complete event list for every test request.
% The filering criteria, annotation prompts, and review procedure are detailed in the supplementary material.

\paragraph{Data overview.}
\label{sec:data:stats}
As summarized in \Cref{tab:data_stats}, the two splits contain 507 videos and 774 requests across 11 scene categories, with durations of 10--120\,s (median 45\,s).
Of these requests, 232 (30\%) involve multiple occurrences and 173 (22\%) contain no target event.
Moreover, 308 requests share their video and event specification with a request of the opposite mode, so identical visual input requires different notification sequences.

The original test split contains 106 requests, of which
29 are randomly held out and excluded from the reported evaluation.
The final evaluation set comprises 77 human-verified requests
from 53 videos with 76 target events: 39 single-occurrence, 17 recurring-event, and 21 no-event requests.
Its \mOnce{} requests contain 18 occurrences after the first target, penalizing models that notify on every visible occurrence.

\begin{table}[!htb]
    \centering
    \caption{\textbf{JIT-Respond dataset statistics.}}
    \label{tab:data_stats}
    \small
    \setlength{\tabcolsep}{6pt}
    \begin{tabular}{@{}lrrr@{}}
        \toprule
        \textbf{Statistics} & \textbf{Train} & \textbf{Test} & \textbf{Total} \\
        \midrule
        Videos             & 436       & 71      & 507 \\
        Requests           & 668       & 106     & 774 \\
        Video duration (h) & 6.40      & 1.08    & 7.48 \\
        Labeled windows    & 36{,}343  & 5{,}408 & 41{,}751 \\
        Confirmed events   & 999       & 188     & 1{,}187 \\
        \bottomrule
    \end{tabular}

\end{table}

\paragraph{Metric design.}
\label{sec:data:eval}
The JIT-Respond evaluator scores raw system outputs without a shared threshold, cooldown, or deduplication. Targets comprise every occurrence for \mEach{}, only the first for \mOnce{}, and none for no-event requests. A timely hit is the first notification matched to a target within 2\,s after its onset. For request $r$, let $T_r$ be its target set, $A_r$ its notification set, and $h_r$ the number of timely hits. RFR requires timely coverage of all targets without extra notifications, with silence required for no-event requests:
\begin{equation}
    \mathrm{RFR}
    =
    \frac{1}{|\mathcal R|}
    \sum_{r\in\mathcal R}
    \mathbf{1}\!\left[h_r=|T_r|=|A_r|\right].
    \label{eq:rfr}
\end{equation}
RFR evaluates notification timing and counts, not textual correctness. We report overall and per-type RFR alongside timely-hit precision, recall, and F1. Matching rules and error categories are detailed in the supplementary material.

\section{Experiments}
\label{sec:experiments}

In this section, we evaluate StreamJIT on JIT-Respond and five external benchmarks, analyze the notification module and its training objectives, and examine response speed and request fulfillment during real-time execution.

\begin{table*}[t]
\centering
\caption{Main results on external proactive response, streaming video understanding, and monitoring-request execution. OVO-Timing reports CRR F1; OVO-Bench reports overall accuracy; StreamingBench reports real-time visual understanding accuracy. PaSBench reports warning precision and F1, SPOT-Bench reports T-F1@5, and JIT-Respond reports RFR. All scores are percentages, and higher is better. Bold and underlined values indicate the best and second-best results in each column, respectively; -- indicates unavailable results. Evaluation details are provided in the appendix.}
\label{tab:main}
\setlength{\tabcolsep}{4pt}
\renewcommand{\arraystretch}{1.15}
\resizebox{\textwidth}{!}{%
\begin{tabular}{@{}lccccccccccc@{}}
\toprule
\multirow{3}{*}{Method}
& \multicolumn{5}{c}{\textbf{Proactive Response}}
& \multicolumn{2}{c}{\textbf{Streaming Video QA}}
& \multicolumn{4}{c}{\textbf{Monitoring-Request Execution}} \\
\cmidrule(lr){2-6}\cmidrule(lr){7-8}\cmidrule(lr){9-12}
& \multirow{2}{*}{OVO-Timing}
& \multicolumn{2}{c}{PaSBench}
& \multicolumn{2}{c}{SPOT-Bench}
& \multirow{2}{*}{OVO-Bench}
& \multirow{2}{*}{StreamingBench}
& \multicolumn{4}{c}{JIT-Respond} \\
& & Prec. & F1 & ABD & PNR & &
& Single & Recurring & No event & Overall \\
\midrule
Qwen3-VL-4B-Instruct~\cite{bai2025qwen3}
& \underline{30.76} & 5.83 & 10.01
& 1.96 & 2.55 & 55.13 & 77.36
& 0.00 & 0.00 & 57.14 & 15.58 \\
OneStreamer-4B~\cite{zeng2026onestreamer}
& 27.48 & 3.84 & 6.90
& \underline{17.51} & \underline{9.80}
& \textbf{68.75} & \textbf{81.88}
& \underline{7.69} & 5.88 & 0.00 & 5.19 \\
MMDuet2-3B~\cite{wang2026mmduet2}
& 17.66 & \underline{9.17} & 9.76
& 8.82 & 4.42 & 52.32 & 77.00
& \underline{7.69} & 0.00 & 61.90 & \underline{20.78} \\
StreamingVLM-7B~\cite{xu2026streamingvlm}
& 6.87 & 3.21 & 5.98
& 1.67 & 0.89 & 47.39 & 74.32
& 2.56 & \underline{11.76} & 9.52 & 6.49 \\
JoyAI-VL-Interaction~\cite{yao2026joyai}
& 4.17 & 8.99 & \underline{14.16}
& -- & -- & 59.49 & 79.44
& 5.13 & 0.00 & 0.00 & 2.60 \\
Dispider~\cite{qian2025dispider}
& 2.08 & 2.85 & 5.32
& 4.63 & 1.96 & 38.83 & 67.64
& 2.56 & 0.00 & \textbf{71.43} & \underline{20.78} \\
Flash-VStream~\cite{zhang2025flash}
& 10.56 & 0.00 & 0.00
& -- & -- & 40.62 & 31.17
& 5.13 & 0.00 & 0.00 & 2.60 \\
VideoLLM-online-8B~\cite{chen2024videollm}
& 2.80 & 6.74 & 10.62
& 16.19 & 6.16 & 3.52 & 35.99
& 0.00 & 5.88 & 38.10 & 11.69 \\
\midrule
\rowcolor{oursblue}
\textbf{StreamJIT (Ours)}
& \textbf{33.00} & \textbf{14.78} & \textbf{16.11}
& \textbf{23.74} & \textbf{10.51}
& \underline{64.32} & \underline{80.75}
& \textbf{33.33} & \textbf{17.65}
& \underline{66.67} & \textbf{38.96} \\
\bottomrule
\end{tabular}%
}
\end{table*}

\subsection{Experimental Setup}
\label{sec:experiments:setup}

Our experimental setup is as follows. \textbf{(1) Datasets.} We train StreamJIT on the complete JIT-Respond training split and follow the protocol in \cref{sec:data}. External benchmarks include OVO-Timing CRR for proactive alerting, PaSBench for risk anticipation, SPOT-Bench for streaming interaction, and OVO-Bench and StreamingBench for streaming video QA. \textbf{(2) Metrics.} We report RFR on JIT-Respond, CRR F1 on OVO-Timing, warning precision and F1 on PaSBench, T-F1@5 on SPOT-Bench ABD and PNR, and accuracy on the two QA benchmarks. \textbf{(3) Baselines.} We compare against Qwen3-VL-4B-Instruct, OneStreamer-4B, MMDuet2-3B, StreamingVLM-7B, JoyAI-VL-Interaction, Dispider, Flash-VStream, and VideoLLM-online-8B. StreamJIT is trained on JIT-Respond; baselines use public checkpoints without additional training on it. All methods share evaluation requests and scoring protocols, access no future frames in streaming evaluations, and retain their native response and delivery mechanisms. \textbf{(4) Implementation.} StreamJIT freezes Qwen3-VL-4B-Instruct and trains the base notification head and residual branch in two stages, both using AdamW with a learning rate of $10^{-4}$. Videos are sampled at 4\,fps; perception updates every second using up to 12 frames from the preceding 3\,s. The notification head uses current features and 8\,s of history, while the residual branch aggregates layers 12, 24, and 36. Further experimental details are provided in the appendix.

\subsection{Main Results}
\label{sec:main_results}

\Cref{tab:main} summarizes results on JIT-Respond and five external benchmarks. We examine complete-request execution, proactive responses across external tasks, and video understanding and question answering.

\textbf{General VQA capability.} It achieves accuracies of 64.32\% on OVO-Bench and 80.75\% on StreamingBench, ranking second among the compared methods on both benchmarks. 
Relative to the Qwen3-VL-4B-Instruct baseline, these represent improvements of 9.19 and 3.39 percentage points, respectively. These results demonstrate competitive video understanding and question answering performance alongside improved proactive notifications.

\textbf{Exact notification module.}
On JIT-Respond, StreamJIT achieves an overall RFR of 38.96\%,
outperforming the strongest model baseline by 18.18 percentage
points. An always-silent policy achieves 27.27\% RFR,
which StreamJIT exceeds by 11.69 percentage points.
Its single-occurrence and recurring-event RFR reach 33.33\%
and 17.65\%, respectively, both the highest among the compared
methods, while it remains silent on 66.67\% of no-event requests.
Since RFR requires timely coverage of all necessary events
without additional notifications, these results reflect joint
control of event coverage and notification counts, rather than
merely increasing outputs to obtain more hits.

Recurring-event requests require the model to repeatedly
distinguish new occurrences from the continuation of an existing
event and to restore the appropriate monitoring state after
each occurrence. These requests therefore test not only local
event recognition but also the consistency of notification
behavior over time.

\textbf{Generalized proactive performance.} On OVO-Timing CRR, StreamJIT achieves the highest F1 of 33.00\%, supporting its ability to determine response timing from context. On PaSBench-Video, it leads in both warning precision and F1, demonstrating a balance between effective warnings and false-alarm control. It also achieves the best scores on both ABD and PNR in SPOT-Bench. These results span contextual triggering, risk anticipation, and streaming interaction, showing that the benefits are not confined to the JIT-Respond setting.

\textbf{Failure cases.} Recurring-event RFR remains at 17.65\%, indicating challenges in maintaining accurate notifications across successive events. Long contexts may complicate event tracking, while a missed or extra alert can invalidate an entire request. Qualitative examples and error breakdowns are provided in the appendix.

\subsection{Latency and Efficiency Analysis}
\label{sec:efficiency}

Unlike the video-time evaluation in \Cref{tab:main}, real-time
RFR uses actual delivery timestamps within the 2\,s response window.
We evaluate compatible methods on 50 requests with 47 target events,
using 1\,Hz updates, one NVIDIA H200 per method, and the same
output-length limit.
Delivery latency spans annotated event onset to complete notification
delivery.
Additional details are provided in the appendix.

\begin{table}[t]
\centering
\caption{Efficiency and real-time fulfillment.
Mean $\pm$ sample standard deviation over three runs.
Latency uses a fixed set of 11 distinct targets matched by all
methods in all runs under the video-time protocol.}
\label{tab:efficiency}
\setlength{\tabcolsep}{3pt}
\renewcommand{\arraystretch}{1.15}
\resizebox{\columnwidth}{!}{%
\begin{tabular}{@{}lccc@{}}
\toprule
Method & Update time (ms) $\downarrow$
& RT-RFR (\%) $\uparrow$ & Latency (s) $\downarrow$ \\
\midrule
Always silent
& -- & 28.00 & -- \\
Qwen3-VL-4B-Instruct
& 1061 & $14.67 \pm 1.15$ & $11.767 \pm 0.200$ \\
OneStreamer-4B
& 333 & $6.67 \pm 1.15$ & $1.791 \pm 0.100$ \\
MMDuet2-3B
& 394 & $22.67 \pm 1.15$ & $1.947 \pm 0.080$ \\
\midrule
\rowcolor{oursblue}
\textbf{StreamJIT (Ours)}
& \textbf{310}
& $\mathbf{42.67 \pm 1.15}$
& $\mathbf{0.509 \pm 0.050}$ \\
\bottomrule
\end{tabular}%
}
\end{table}

StreamJIT achieves the lowest update time and delivery latency
among the compared models, while exceeding the always-silent
baseline by 14.67 percentage points in real-time RFR.

\textbf{Execution modes.}
\Cref{tab:execution_modes} compares three execution modes of
StreamJIT on a single H100.
Advance preparation reduces both end-to-end latency and
post-decision waiting compared with serial and triggered
asynchronous execution.

Compared with triggered asynchronous execution, advance
preparation reduces mean delivery latency from 1.36\,s to
0.92\,s, a reduction of approximately 32\%, and shortens
the median post-decision waiting time from 0.89\,s to 0.37\,s.
Its real-time RFR matches that of serial execution.

\begin{table}[t]
\centering
\caption{Execution modes on a single H100.
Latency is the mean time from event onset to complete delivery;
wait is the median time from decision to complete delivery.}
\label{tab:execution_modes}
\fontsize{8}{9.5}\selectfont
\setlength{\tabcolsep}{3.5pt}
\renewcommand{\arraystretch}{1.15}
\begin{tabular}{@{}lccc@{}}
\toprule
Mode
& RT-RFR (\%) $\uparrow$
& Latency (s) $\downarrow$
& Wait (s) $\downarrow$ \\
\midrule
Serial
& \textbf{38.96} & 1.98 & 1.23 \\
Triggered async.
& 36.36 & 1.36 & 0.89 \\
\midrule
\rowcolor{oursblue}
\textbf{Advance (Full)}
& \textbf{38.96} & \textbf{0.92} & \textbf{0.37} \\
\bottomrule
\end{tabular}
\vspace{-1em}
\end{table}

\subsection{Ablation Studies}
\label{sec:ablation}

We ablate StreamJIT on the 77-request main evaluation set using
the real-time replay setup of \Cref{sec:efficiency}.
Variants share the backbone, answer generator, decision threshold,
minimum notification interval, and delivery rules unless ablated.
Retraining uses the same data, seed, and step count.

\begin{table}[t]
\centering
\caption{Ablations on the 77-request main evaluation set (\%).
RT-RFR uses actual delivery times; P, R, and F1 measure timely hits.}
\label{tab:ablation}
\fontsize{8}{9.5}\selectfont
\setlength{\tabcolsep}{3.5pt}
\renewcommand{\arraystretch}{1.15}
\begin{tabular}{@{}lccccc@{}}
\toprule
Variant
& RFR $\uparrow$
& RT-RFR $\uparrow$
& P $\uparrow$
& R $\uparrow$
& F1 $\uparrow$ \\
\midrule
w/o Notification Head
& 22.08 & 19.48 & 8.81 & \textbf{68.42} & 15.62 \\
w/o Sequence Objective
& 27.27 & 29.87 & 27.50 & 28.95 & 28.21 \\
w/o State Supervision
& 35.06 & 33.77 & 34.92 & 28.95 & 31.65 \\
w/o Timing Window
& 37.66 & 35.06 & 28.70 & 40.79 & 33.70 \\
w/o Count Constraint
& 36.36 & 33.77 & 31.52 & 38.16 & 34.52 \\
\midrule
\rowcolor{oursblue}
\textbf{StreamJIT (Full)}
& \textbf{38.96}
& \textbf{38.96}
& \textbf{37.18}
& 38.16
& \textbf{37.66} \\
\bottomrule
\end{tabular}

\end{table}

\textbf{Notification head.}
Removing the notification head raises recall to 68.42\% but
produces 7.6$\times$ as many alerts, reducing precision to
8.81\% and RFR to 22.08\%.
Only 9.52\% of no-event requests remain silent, versus
66.67\% for Full. The higher recall obtained by removing the notification head is accompanied by a large increase in extra alerts and a decline in complete-request success. This shows that proactive monitoring requires both detecting target events and suppressing unnecessary outputs to satisfy the user's notification-frequency requirements.

\textbf{Sequence objective.}
Replacing sequence supervision with weighted BCE reduces RFR
to 27.27\% and real-time RFR to 29.87\%, versus 38.96\% for Full
on both metrics.
On the 29 held-out requests, Full also improves over BCE:
fulfilled requests increase from 4 to 8 and F1 from 62.55\%
to 73.33\%, while missed events decrease from 31 to 24 and
extra notifications from 66 to 40.
These results suggest that sequence supervision helps reduce
both missed events and excess notifications, improving
complete-request fulfillment.

\textbf{Event-level constraints.}
Without state supervision, recall drops from 38.16\% to
28.95\%, suggesting that event-stage supervision helps
identify notification opportunities.
Removing the timing window increases recall to 40.79\%
but reduces precision from 37.18\% to 28.70\% and F1 to 33.70\%.
The recall gain therefore comes at the cost of more
notifications that fail to match targets within the valid window.
Without the count constraint, recall remains at 38.16\%,
while precision falls to 31.52\%, indicating that additional
notifications do not yield more timely hits.
Together, these results support event-stage supervision
and joint control of notification timing and counts.
\section{Conclusion}
\label{sec:conclusion}

We presented StreamJIT, combining duplex inference and temporal
notification for advance answer preparation and selective delivery,
alongside JIT-Respond for evaluating complete monitoring requests.
Experiments demonstrate improved proactive responses and faster
answer delivery. However, notification control across successive
events remains challenging, and RFR does not assess textual
correctness. The evaluation set is limited in size, and the findings
warrant further validation on larger-scale datasets.
Future work will improve event tracking over long contexts and
incorporate content quality into evaluation.
{
    \small
    \bibliographystyle{ieeenat_fullname}
    \bibliography{main}
}



\end{document}